\documentclass[lettersize,journal]{IEEEtran}
\usepackage{amsmath,amsfonts}
\usepackage{algorithmic}
\usepackage{algorithm}
\usepackage{array}
\usepackage[caption=false,font=normalsize,labelfont=sf,textfont=sf]{subfig}
\usepackage{textcomp}
\usepackage{stfloats}
\usepackage{url}
\usepackage{verbatim}
\usepackage{graphicx}
\usepackage{cite}
\usepackage{kotex}
\usepackage{cleveref}
\usepackage{cleveref}
\usepackage{booktabs}

\crefname{figure}{Fig.}{Figs.}
\Crefname{figure}{Fig.}{Figs.}

\crefname{table}{Table}{Tables}
\Crefname{table}{Table}{Tables}

\crefname{equation}{}{}
\Crefname{equation}{Equation}{Equations}

\usepackage{amsmath}
\usepackage{mathtools}
\usepackage{multirow}
\usepackage{makecell}
\usepackage{eso-pic}

\def\BibTeX{{\rm B\kern-.05em{\sc i\kern-.025em b}\kern-.08em
    T\kern-.1667em\lower.7ex\hbox{E}\kern-.125emX}}
\usepackage{balance}

\begin{document}

\AddToShipoutPictureBG*{%
  \AtPageUpperLeft{%
    \put(0,-28pt){%
      \parbox{\paperwidth}{\centering\footnotesize
        This work has been submitted to the IEEE for possible publication.\\
        \textit{Copyright may be transferred without notice, after which this version may no longer be accessible.}%
      }%
    }%
  }%
}

\title{Co-Optimization of Robot Base and Trocar Port Placement for Software-Defined RCM Laparoscopic Manipulators}
\author{Jeonghyeon Yoon$^1$, Hyeongjun Yang$^1$, Jaeyeong Seo$^1$, Seongwon Won$^1$, Sungwoo Choi$^2$, Mingu Jang$^2$, Cholin Kim$^1$, Minho Hwang$^{1\dagger}$

\thanks{$^\dagger$ Corresponding author}
\thanks{$^1$Department of Robotics and Mechatronics Engineering, DGIST, Daegu, 42988, Republic of Korea
        {\tt\footnotesize \{yjh1434, gudwns.4192, wodud4865, swwon20, cholin, minho\}@dgist.ac.kr}}%
\thanks{$^2$School of Undergraduate Studies, DGIST, Daegu, 42988, Republic of Korea
        {\tt\footnotesize \{tjddn0419, min91028\}@dgist.ac.kr}}%
}

% \markboth{IEEE TRANSACTIONS ON AUTOMATION SCIENCE AND ENGINEERING, VOL. 00, NO. 0, OCTOBER 2026}%
% {How to Use the IEEEtran \LaTeX \ Templates}

\maketitle

\begin{abstract}
Software-defined remote center of motion (RCM) control enables general-purpose serial manipulators to perform robot-assisted minimally invasive surgery. However, the robot base and trocar ports must be positioned to accommodate the robot geometry and target surgical workspace. Manual placement can require repeated adjustments and leave some targets unreachable. We propose a Base and Port Placement Optimization (BPO) framework for automated preoperative setup planning. The framework first reduces the candidate search space using geometric reach constraints. It then optimizes multiple initial placements in parallel on a GPU, repeatedly identifying workspace targets that require the largest and smallest shoulder to wrist distances and updating the base and port variables accordingly. Top-ranked candidates are verified using full-body inverse kinematics and collision checking. Numerical evaluations of UR3, FR3, and RB-Y1 in three laparoscopic scenarios show a reduction of up to 93.9\% in nominal search-space volume. Joint optimization achieved inverse-kinematics feasibility at all evaluated workspace samples. The complete pipeline, including verification, required approximately 52 s on average on the tested desktop GPU. These results support the use of BPO for computational setup planning across different manipulator configurations.

\vspace{1ex}
\textit{Note to Practitioners}---This work addresses the repeated adjustments involved in positioning general-purpose robots for minimally invasive surgery. Given a robot model, instrument dimensions, a patient-surface model, and a target workspace, the proposed planner recommends robot-base and trocar-port locations. It screens out unsuitable placement regions and checks candidate setups against modeled reach and collision constraints. The complete planning process required approximately 52 s on average on the tested desktop GPU, suggesting potential for integration into preoperative preparation. The current framework assumes a static patient model and automates placement computation rather than physical docking or trocar insertion. It does not account for anatomical motion during surgery. Because placement errors can reduce workspace reachability, post-placement verification or replanning may be needed before use. The effect on total operating-room preparation time has not been evaluated.

\vspace{1ex}
\textit{Index Terms}---Surgical robotics, placement optimization, software-defined RCM, GPU acceleration, operating room automation.

\end{abstract}

\section{Introduction}
\IEEEPARstart{R}{obot}-Assisted Minimally Invasive Surgery (RAMIS) involves inserting surgical instruments through trocar ports placed on the patient's abdominal wall. Consequently, the instruments must adhere to the Remote Center of Motion (RCM) constraint centered at the port.
Early RAMIS systems mechanically enforced the RCM using mechanisms such as four-bar linkages~\cite{Kim2019, Begey2020}. Recently, applying software-defined RCM to multi-degree-of-freedom (DoF) serial manipulators has been investigated for next-generation surgical robots, as it simplifies hardware design while increasing placement flexibility~\cite{Sandoval2017, Aghakhani2013, Rayyan2023, atar2025humanoids}. This approach enables the flexible integration of various general-purpose manipulators into laparoscopic surgery, even in environments without dedicated surgical robot platforms.

\begin{figure}[t!]
  \centering
  \includegraphics[width=\linewidth]{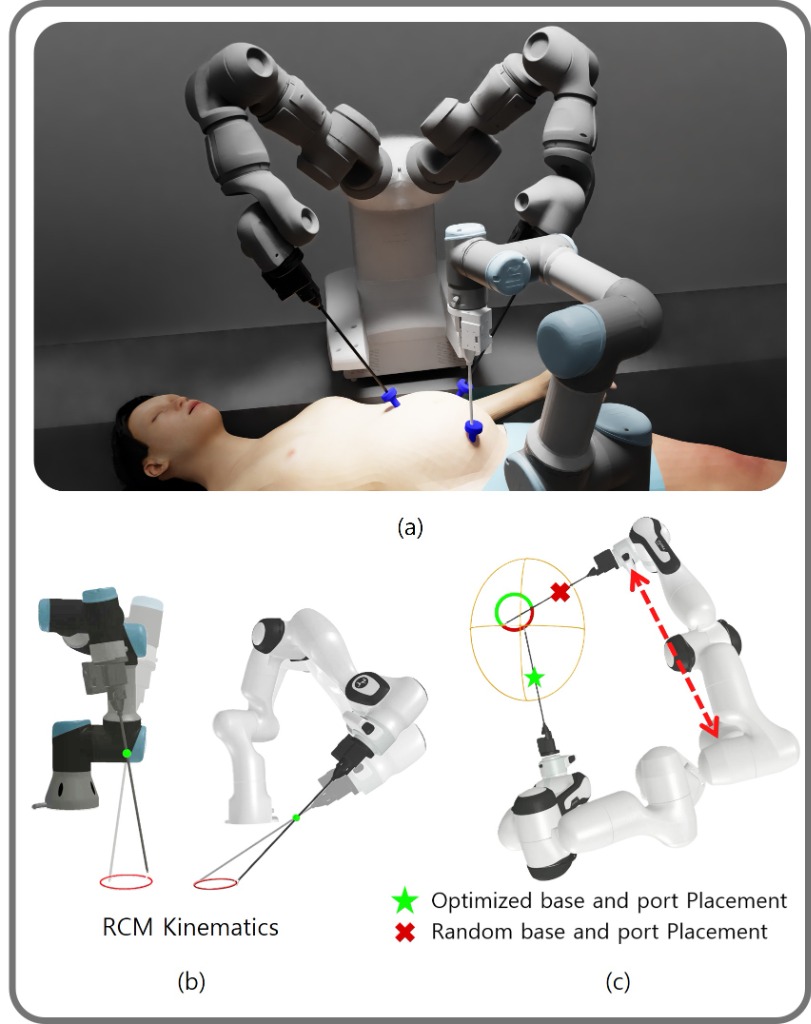}
  \caption{
   Overview of software-defined RCM laparoscopic manipulation and base--port co-optimization. 
    (a) Illustrative laparoscopic setup with general-purpose manipulators. 
    (b) RCM-constrained motion without a dedicated mechanical RCM mechanism. 
    (c) Schematic comparison of unoptimized and optimized placements, illustrating how base and port locations affect arm configuration and target reachability.
  }
  \label{fig:intro}
\end{figure}

However, introducing such heterogeneous general-purpose manipulators into actual surgical environments poses significant challenges during the setup process, which determines the robot base and port placements. Dedicated surgical robots, such as the da Vinci Surgical System, are widely used in clinics and are designed and operated at the system level by comprehensively considering the specific surgical workspace, instrument geometry, port placement, and docking procedure~\cite{Pathak2017}. In contrast, general-purpose manipulators are not inherently designed for laparoscopic workspaces with trocar constraints. Therefore, simply applying software-defined RCM cannot guarantee kinematic feasibility across the entire workspace. Under improper base and port placements, the robot may experience joint limit violations, singular configurations, or a lack of inverse kinematics (IK) solutions during surgery~\cite{doi:10.1177/00031348241248696}. Manual placement causes trial-and-error and can delay operating room preparation. Thus, an automated setup planning framework is helpful for preventing these issues~\cite{Adhami2003, Feng2017, Gussago2025, Collins2021, Sun2007, Yoon2024}.

The posture of the robot base (or the torso of a humanoid) determines the globally reachable workspace for the surgical site. Meanwhile, the port location significantly affects the kinematic range of motion of the manipulator, depending on the insertion depth of the surgical instrument penetrating the abdominal wall. In other words, moving the base alone may not fully resolve reachability issues; it is a strongly coupled problem that requires the simultaneous adjustment of port locations.

To automate the pre-operative setup planning of laparoscopic surgical systems based on heterogeneous general-purpose manipulators, this study proposes a GPU-parallelized framework for the simultaneous optimization of robot base and trocar port placements (Base and Port Placement Optimization; BPO). The main contributions are as follows:

\begin{itemize}
  \item \textbf{Co-optimization for Setup Automation}: A multi-start nonlinear optimization model is presented that jointly determines the robot base and multiple port locations for heterogeneous serial manipulators under a software-defined RCM environment.
  
  \item \textbf{Deterministic Pruning and Dynamic Worst-case Search}: A multi-start optimization technique with geometric screening is introduced that deterministically prunes the clearly infeasible search space using geometric limits, and dynamically tracks and updates the most kinematically challenging target (worst-case target) in the workspace whenever the placement is updated.
  
  \item \textbf{GPU-Parallelized Implementation \& Heterogeneous Robot Evaluation}: A GPU-parallelized optimization structure is implemented capable of evaluating a large-scale set of candidates simultaneously. By evaluating three heterogeneous robots and three laparoscopic scenarios, the practical effectiveness of the algorithm is demonstrated in securing kinematic feasibility within the evaluated workspace during limited surgical preparation time.
\end{itemize}

\begin{figure*}[t!]
  \centering
  \includegraphics[width=\linewidth]{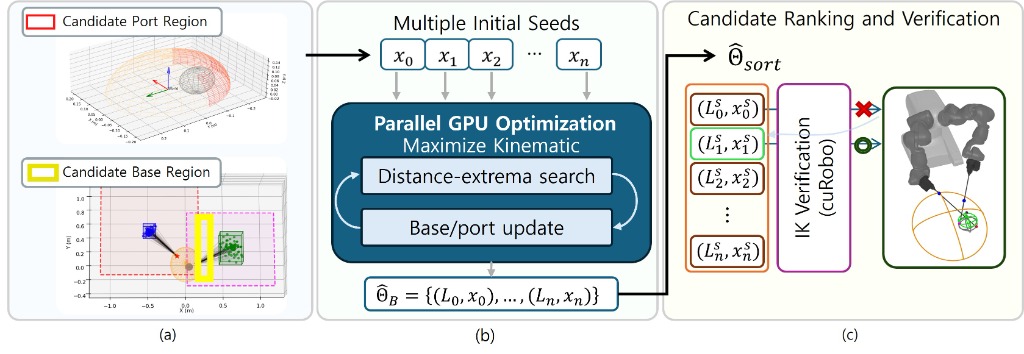}
  \caption{
    Overview of the proposed hybrid base and port placement optimization framework. 
    (a) Deterministic search space pruning of the valid search space for the robot base and ports using instrument length and kinematic back-projection.
    (b) GPU-accelerated multi-start nonlinear optimization that explores the worst-case target in the surgical workspace and updates the base and port placements based on multiple initial seeds to maximize kinematic feasibility.
    (c) Feasibility verification that sorts the optimization results for each initial seed and sequentially verifies collisions and joint limits using the GPU-parallelized inverse kinematics library (cuRobo) starting from the highest rank.
  }
  \label{fig:overview}
\end{figure*}

%=============================================================
\section{Related Works}
%=============================================================

\subsection{Software-Defined RCM and Universal Surgical Robots}
While early RAMIS research focused on designing dedicated mechanisms that mechanically enforce the RCM constraint, recent studies have explored software-defined RCM control using redundant general-purpose manipulators. Sandoval et al.~\cite{Sandoval2017} and Kastritsi et al.~\cite{Kastritsi2020} proposed projecting the RCM constraint into the null-space in torque-controlled redundant manipulators. Rayyan et al.~\cite{Rayyan2023} improved the end-effector trajectory tracking performance under RCM constraints using differential kinematics control, and Rodriguez et al.~\cite{rodriguez2026open} proposed a closed-form velocity-based analytical controller.

Notably, Liang et al.~\cite{Liang2026} developed the LapSurgie framework based on the Unitree G1 humanoid, demonstrating the feasibility of applying humanoids to \textit{in vivo} laparoscopic surgery~\cite{liang_vivo_2026}. However, while these existing studies focus primarily on the low-level implementation and control of software-defined RCM, they do not pre-optimize kinematic feasibility across the entire workspace. This lack of automated pre-operative planning may lead to unreachable blind spots during surgery and frequent robot repositioning. This study shifts the focus from low-level RCM control to high-level setup planning, abstracting the RCM control via a geometric decoupling technique to robustly secure kinematic feasibility through pre-operative optimization.

\subsection{Robot Base and Port Placement Optimization}
Placement optimization considering the robot's reachable range has been treated as a major consideration during surgical robot setup. Weede et al.~\cite{Weede2012} proposed a knowledge-based system for port placement and robot setup optimization. Subsequently, inverse reachability map-based base optimization~\cite{Sundaram2022} and simultaneous placement optimization for dedicated multi-arm systems~\cite{Di2021} have been studied. Recently, Zhang et al.~\cite{zhang2026humanoids} optimized humanoid base and tool-mount orientation using discretized capability maps.

However, as summarized in \cref{tab:related_works}, most existing studies on joint optimization for RAMIS either assume dedicated robots with mechanical RCM or fix one of the key variables (base or port) due to the computational complexity arising from the strong coupling between them. Instead of solely co-optimizing the placement, this study distinguishes itself by focusing on the following core elements: 1) applying software-defined RCM for heterogeneous serial manipulators, and 2) concurrently determining the placement of a shared torso and multiple ports by enabling efficient continuous evaluation via GPU-parallelized multi-start optimization.

\subsection{GPU-Accelerated and Bilevel Optimization in Robotics}
Recently, GPU-based tensorized operations have improved computational efficiency for high-dimensional robotic motion planning (e.g., cuRobo~\cite{Sundaralingam2023}, SPaSM~\cite{Chen2025_SPaSM}, Kino-PAX~\cite{10844318}). Because the proposed BPO problem requires repetitive, large-scale candidate evaluation to resolve the non-convex coupling between the robot base and ports, GPU parallelization is well-suited for this task. Thus, this study organically integrates deterministic geometric pruning with GPU-accelerated multi-start nonlinear optimization to effectively search the high-dimensional placement space within a practical timeframe.

\begin{table}[h]
  \caption{Comparison of Setup Optimization Frameworks for RAMIS}
  \label{tab:related_works}
  \centering
  \begin{tabular}{l c c c}
    \hline\hline
    \textbf{Method} & \textbf{RCM Type} & \textbf{Variables} & \textbf{Robot} \\
    \hline
    Weede et al.~\cite{Weede2012} & Mechanical & Base & Single \\
    Sundaram et al.~\cite{Sundaram2022} & Mechanical & Base & Dual \\
    Di et al.~\cite{Di2021} & Mechanical & Base+Port & Multi \\
    Zhang et al.~\cite{zhang2026humanoids} & Software & Base+Mount & Humanoid \\
    \textbf{Proposed} & \textbf{Software} & \textbf{Base+Port} & \textbf{General Arm} \\
    \hline\hline
  \end{tabular}
\end{table}

%=============================================================
\section{Methods}
%=============================================================

The ultimate goal of this study is to algorithmically automate the setup of a laparoscopic surgical robot utilizing a general-purpose serial manipulator. As a prerequisite for this, the hardware adapter is first introduced for attaching laparoscopic instruments to the end of the serial manipulator and the software-defined RCM actuation principle. Based on this system configuration, a three-stage hybrid placement optimization pipeline is proposed: 1) search-space pruning, 2) multi-start optimization with worst-case target update, and 3) full-IK/collision feasibility verification. Given the robot model, tool geometry, patient abdominal geometry, and target surgical workspace as inputs, the pipeline automatically outputs the optimal robot base pose and trocar port locations. Through this, this study aims to reduce the surgical robot setup time and further contribute to the vitalization of automated laparoscopic surgery research utilizing general-purpose robots. This model is primarily based on a dual-arm robot system ($|H|=2$), but is equally compatible and applicable to a single-arm system ($|H|=1$), where $H$ denotes the set of manipulator arms.

%-------------------------------------------------------------
\subsection{Prerequisite: Hardware Adapter and RCM Kinematics}
%-------------------------------------------------------------

\begin{figure}[h]
  \centering
  \includegraphics[width=0.9\linewidth]{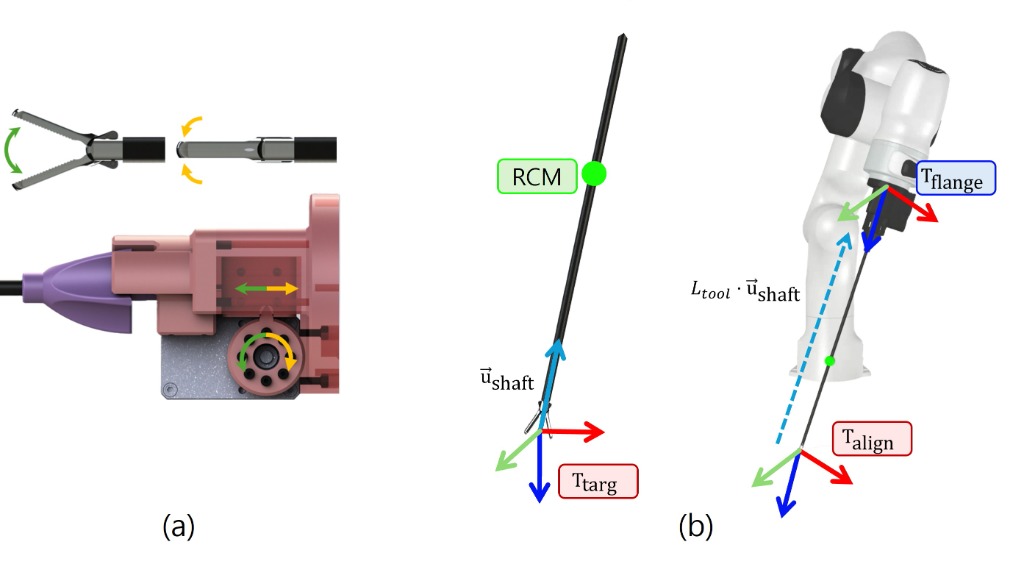}
  \caption{
    Diagram of the hardware adapter and geometric decoupling for realizing a universal surgical robot platform.
    (a) Hardware adapter designed to attach a laparoscopic instrument to the robot flange.
    (b) Geometric mapping process that algebraically transforms a virtual surgical target pose ($\mathbf{p}_{targ}, \mathbf{R}_{targ}$) into a robot flange pose ($\mathbf{p}_{flange}$) for inverse kinematics calculation to satisfy the RCM constraint.
  }
  \label{fig:method_decoupling}
\end{figure}

As a prerequisite for applying heterogeneous general-purpose serial manipulators to a laparoscopic surgical environment, this study utilizes a compact hardware adapter that directly attaches laparoscopic instruments without a complex mechanical RCM mechanism. Concurrently, a geometric decoupling technique is proposed that assists the general-purpose robot arm in calculating IK solutions that satisfy the RCM constraint via software.

In laparoscopic surgery, the surgical instrument must always pass through the trocar (RCM) location. Consequently, the 2-DoF rotational motions (pitch, yaw) perpendicular to the instrument shaft direction are strongly coupled with the position of the instrument tip, resulting in a loss of 2 independent DoFs. Therefore, an arbitrary 6-DoF target pose commanded at the end-effector cannot be fully satisfied; it is essential to map this into an achievable 4-DoF pose (3-DoF for position + 1-DoF for roll rotation around the instrument shaft) under the RCM constraint.

The proposed approach requires neither jacobian null-space projection nor hardware-dependent analytical solutions. Instead, as illustrated in \Cref{fig:method_decoupling}, we algebraically map the target tip pose $(\mathbf{p}_{targ}, \mathbf{R}_{targ})$ and RCM location $\mathbf{p}_{rcm}$ to a robot flange pose.
First, to satisfy the RCM constraint, the shaft direction $\mathbf{u}_{shaft}$ is calculated as follows, indicating the direction the instrument shaft must face.
\begin{equation}
\mathbf{u}_{shaft} = \frac{\mathbf{p}_{rcm} - \mathbf{p}_{targ}}{\|\mathbf{p}_{rcm} - \mathbf{p}_{targ}\|}
\label{eq:ushaft}
\end{equation}
Next, $\mathbf{R}_{align}$ denotes the minimum rotation that aligns the reference Z-axis ($\mathbf{z}_{0}$) of the instrument coordinate frame with $\mathbf{u}_{shaft}$.
\begin{equation}
\mathbf{R}_{align} = \operatorname{Rot}(\mathbf{z}_{0} \rightarrow \mathbf{u}_{shaft})
\label{eq:ralign}
\end{equation}
In this state, the only independently controllable rotational DoF is the roll rotation ($\theta_{roll}$) around the instrument shaft. Thus, only the Z-axis roll angle is extracted from the relative rotation component ($\mathbf{R}_{align}^T \mathbf{R}_{targ}$) of the original target rotation $\mathbf{R}_{targ}$ with respect to $\mathbf{R}_{align}$ to calculate the final 4-DoF target orientation $\mathbf{R}_{final}$.
\begin{equation}
\mathbf{R}_{final} = \mathbf{R}_{align} \operatorname{Rot}_z(\theta_{roll})
\label{eq:rfinal}
\end{equation}
Finally, the robot flange pose $(\mathbf{p}_{flange}, \mathbf{R}_{flange})$ is then calculated by performing a linear back-projection from the determined instrument tip position along the instrument shaft direction by the physical length of the surgical instrument ($L_\mathrm{tool}$).
\begin{equation}
\begin{split}
\mathbf{p}_{flange} &= \mathbf{p}_{targ} + L_\mathrm{tool} \cdot \mathbf{u}_{shaft} \\
\mathbf{R}_{flange} &= \mathbf{R}_{final} \mathbf{R}_{offset}^T
\end{split}
\label{eq:backproj}
\end{equation}
where $\mathbf{R}_{offset}$ is the fixed rotational transformation between the flange and the instrument, determined by the adapter design.

Because the flange pose calculated through this geometric mapping is a general Cartesian target pose where the RCM constraint has been algebraically resolved, general-purpose IK solvers such as cuRobo~\cite{Sundaralingam2023} or Mink~\cite{Zakka_Mink_Python_inverse_2026} can be utilized to derive the final joint angle solutions. This enables precise software-based implementation of RCM across various 6-DoF and 7-DoF commercial robots.

While Rodriguez et al.~\cite{rodriguez2026open} controlled the software RCM via an analytical controller at the velocity level, this position-level geometric decoupling method was adopted to perform large-scale tensor-based optimization capable of simultaneously evaluating a large number of placement candidates. This allowed integration with parallel IK computation infrastructure and abstracted a general-purpose manipulator into a platform satisfying the RCM constraint. Based on this abstracted kinematic model, the Base and Port Placement Optimization (BPO) problem, which encompasses the entire surgical workspace, is formally defined and addressed in the following sections.

%-------------------------------------------------------------
\subsection{Phase I: Problem Formulation}
%-------------------------------------------------------------
The manipulator system addressed in this paper encompasses both single-arm robots and dual-arm humanoid robot structures. For intuitive understanding and generalization of the formulations, the topmost reference link where the robot arm begins is universally referred to as the 'base' hereafter.

Considering the uncertainties in clinical environments, the primary objective of placement optimization is to ensure kinematic feasibility for an arbitrary target $\mathbf{t}$ within a spherically modeled workspace $\mathcal{W}_h$ (center $\mathbf{c}_\mathrm{ws}$, radius $R_\mathrm{ws}$). 
Due to the nature of pivot motion centered at the trocar port $\mathbf{P}_h$, the relative placement of the port and the workspace significantly affects the required kinematic displacement of the robot arm. 
Consequently, the robot base and port locations are strongly coupled variables governing reachability, and this section presents a mathematical model to jointly optimize them.

\begin{figure}[t!]
  \centering
  \includegraphics[width=\linewidth]{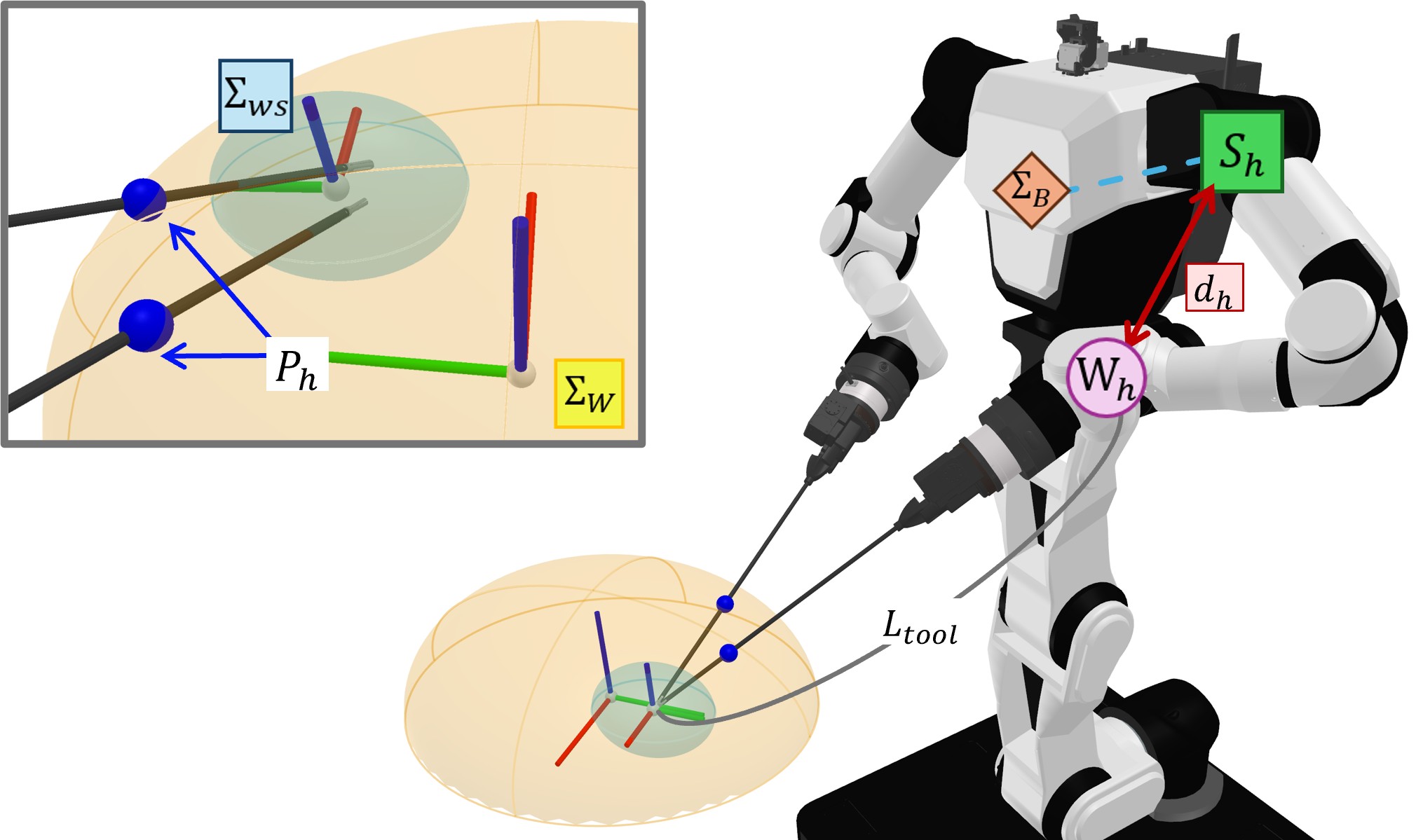}
  \caption{
    Coordinate frames and geometric model used for placement optimization. 
    The robot base pose determines the shoulder position $\mathbf{S}_h$, while the port $\mathbf{P}_h$ and target $\mathbf{t}$ determine the required wrist position $\mathbf{W}_h$ under the RCM constraint. The shoulder--wrist distance $d_h$ serves as the geometric reachability surrogate. The target workspace and abdominal surface are expressed in the world frame.
  }
  \label{fig:surgh1}
\end{figure}

\subsubsection{Optimization Variables}
The patient's abdominal wall structure is modeled as an ellipsoidal surface with semi-axes $(a_\mathrm{wall}, b_\mathrm{wall}, c_\mathrm{wall})$ centered at the origin of the world frame $\Sigma_W$. The optimization variable $\mathbf{x}$ is formulated by concatenating the posture parameters of the robot base and the spherical coordinates $(u_h, v_h)$ of the port where the manipulator $h \in \mathcal{H}$ (e.g., $\mathcal{H}=\{R, L\}$ for a dual-arm system, or $\mathcal{H}=\{S\}$ for a single-arm system) will be inserted. Based on a dual-arm humanoid robot, which possesses the highest degrees of freedom covered in this study, the optimization variable $\mathbf{x}$ is composed of the following 8-dimensional vector:
\begin{equation}
  \mathbf{x} = [b_x,\, b_y,\, \Delta\psi,\, \Delta\theta,\, u_R,\, v_R,\, u_L,\, v_L]^\top \in \mathbb{R}^8.
  \label{eq:optvar}
\end{equation}
Here, $(b_x, b_y)$ denotes the horizontal position coordinates of the base on $\Sigma_W$, while the vertical height $b_z$ is given as a constant. $\Delta\psi$ and $\Delta\theta$ are the yaw and pitch rotational offsets, respectively, with respect to the forward direction in which the base faces the world. If a specific joint is absent depending on the robot's hardware geometry, the corresponding variable is excluded from $\mathbf{x}$. For instance, a single-arm robot mounted on a mobile base constitutes a 5-dimensional space excluding $\Delta\theta$.

The 3D Cartesian port location $\mathbf{P}_h$ is mapped as follows:
\begin{equation}
  \mathbf{P}_h(u_h, v_h) =
  \begin{bmatrix}
    a_\mathrm{wall} \cos u_h \sin v_h \\
    b_\mathrm{wall} \sin u_h \sin v_h \\
    c_\mathrm{wall} \cos v_h
  \end{bmatrix}.
  \label{eq:port}
\end{equation}
The homogeneous transformation matrix $\mathbf{T}_{B}(\mathbf{x})$ from the robot's base center frame $\Sigma_{B}$ to the world frame $\Sigma_W$ is constructed as follows, including the baseline orientation angle $\psi_0 = \mathrm{atan2}(-b_y, -b_x)$ that directs the base toward the patient's center:
\begin{equation}
  \mathbf{T}_{B} = 
  \begin{bmatrix} 
    \mathbf{R}_z(\psi_0 + \Delta\psi)\mathbf{R}_y(\Delta\theta) & \begin{pmatrix}b_x \\ b_y \\ b_z\end{pmatrix} \\ 
    \mathbf{0}^\top & 1 
  \end{bmatrix},
  \label{eq:chest_tf}
\end{equation}
where $\mathbf{R}_z(\cdot)$ and $\mathbf{R}_y(\cdot)$ denote the 3D rotation matrices about their respective principal axes. (Note that posture offset variables not included in the optimization variable $\mathbf{x}$ according to the robot model are fixed to $0$.)

\subsubsection{Geometric Reachability Surrogate Metric}
Given an arbitrary target lesion point $\mathbf{t} \in \mathcal{W}_h$ within the workspace under the RCM constraint, the position of the manipulator's wrist frame $\mathbf{W}_h(\mathbf{t})$ is expressed by the effective length $L_\mathrm{eff\_tool} = L_\mathrm{tool} + L_\mathrm{wrist}$ of the surgical instrument and the robot's last link as follows:
\begin{equation}
  \mathbf{W}_h(\mathbf{t}) = \mathbf{t} + L_\mathrm{eff\_tool} \cdot \frac{\mathbf{P}_h - \mathbf{t}}{\|\mathbf{P}_h - \mathbf{t}\|}.
  \label{eq:wrist}
\end{equation}
Since the left and right shoulder coordinates ${}^{B}\mathbf{S}_h$ relative to the base frame are given as fixed constants due to the inherent kinematic characteristics of the robot hardware, the final shoulder location $\mathbf{S}_h(\mathbf{x})$ relative to the world frame is derived as:
\begin{equation}
  \mathbf{S}_h = \mathbf{T}_{B}(\mathbf{x}) \cdot {}^{B}\mathbf{S}_h.
  \label{eq:shoulder}
\end{equation}

At this point, the shoulder-wrist distance $d_h(\mathbf{x}, \mathbf{t})$ is defined as a geometric reachability surrogate metric to approximate whether the robot arm can reach the target point $\mathbf{t}$ under the RCM geometry:
\begin{equation}
  d_h(\mathbf{x}, \mathbf{t}) = \|\mathbf{W}_h(\mathbf{t}) - \mathbf{S}_h(\mathbf{x})\|.
  \label{eq:swd}
\end{equation}
To prevent situations where the manipulator arm is completely folded or fully extended, a lower margin $d_\mathrm{min}$ and an upper margin $d_\mathrm{max}$ are established to roughly bound the valid kinematic limits. The ideal extension state $d_\mathrm{mid}$ is set to the midpoint between $d_\mathrm{min}$ and $d_\mathrm{max}$. Note that this surrogate metric does not guarantee actual IK feasibility or high manipulability, but rather serves to guide the optimization process toward kinematically favorable configurations. The specific midpoint values $d_\mathrm{mid}$ for each evaluated robot model are detailed in \Cref{tab:ablation}.

\subsubsection{Kinematic Reachability Objective}
The final simultaneous robot base and port placement optimization problem is formulated to minimize the sum of squared deviations from the ideal extension state ($d_\mathrm{mid}$) to the worst-case kinematic extension and retraction states ($\max d_h$ and $\min d_h$) when the robot arm covers the entire workspace. The final mathematical model, coupled with coarse geometric clearance constraints to maintain basic safety in the operating room, is as follows:

\begin{equation}
  \begin{aligned}
    \min_{\mathbf{x}} \quad & \sum_{h \in \mathcal{H}} \Biggl\{ \Bigl(\max_{\mathbf{t} \in \mathcal{W}_h} d_h(\mathbf{x}, \mathbf{t}) - d_\mathrm{mid}\Bigr)^2 \\
    & \qquad\qquad + \Bigl(\min_{\mathbf{t} \in \mathcal{W}_h} d_h(\mathbf{x}, \mathbf{t}) - d_\mathrm{mid}\Bigr)^2 \Biggr\} \\
    \text{s.t.} \quad & \mathbf{x}_\mathrm{min} \le \mathbf{x} \le \mathbf{x}_\mathrm{max}, \\
    & \|\mathbf{P}_i - \mathbf{P}_j\| \ge D_\mathrm{port}, \quad \forall i \neq j, \\
    & \frac{b_x^2}{(a_\mathrm{wall} + D_\mathrm{safety})^2} + \frac{b_y^2}{(b_\mathrm{wall} + D_\mathrm{safety})^2} \ge 1,
  \end{aligned}
  \label{eq:optimization}
\end{equation}

where $D_\mathrm{port}$ is the minimum required coarse geometric clearance between trocar ports (applied as $8\,\mathrm{cm}$ in this study), and the patient's abdominal wall is modeled as an ellipsoid with semi-axes $(a_\mathrm{wall}, b_\mathrm{wall})$ centered at the world coordinate frame ($\Sigma_W$) origin. $D_\mathrm{safety}$ is the coarse safety distance offset for the robot base. While formulated above as hard constraints, these distance requirements are implemented as soft penalty terms in the actual GPU objective function to ensure differentiability.

%=============================================================
\subsection{Deterministic Search Space Pruning}
%=============================================================

The approach of deterministically pruning the search space by analyzing the conservatively pruned candidate region within the placement space $\mathcal{X}$ allows for rapid and efficient derivation of optimal solutions. It is important to note that this geometric pruning step does not guarantee full IK solutions or point-wise self-collision-free postures; instead, it rapidly eliminates clearly unreachable blind spots, leaving the fine-grained validation to the final feasibility verification stage.
This section describes a method for deterministically constructing a valid initial seed set $\{\mathbf{x}_i\}_{i=1}^N$ to be input into the optimization (\cref{fig:overview}(a)) by organically combining the geometry of the workspace and the abdominal wall, the length of the surgical instrument, and the kinematic information of the manipulator.

\subsubsection{Port Space Pruning}
For the surgical instrument to reach the entire surgical workspace within the abdomen, a conservatively pruned candidate port region can be defined based on the location of the workspace and the instrument length ($L_\mathrm{tool}$). 
According to the geometric characteristics of the spherically defined workspace $\mathcal{W}_h$, the distance from the trocar port $\mathbf{P}_h$ to the farthest boundary point within the workspace is expressed as $\|\mathbf{P}_h - \mathbf{c}_\mathrm{ws}\| + R_\mathrm{ws}$. 
Therefore, the condition for the surgical instrument to physically reach all areas, including the rearmost boundary of the workspace, is as follows:
\begin{equation}
    \begin{aligned}
        \|\mathbf{P}_h - \mathbf{c}_\mathrm{ws}\| &\le L_\mathrm{tool} - R_\mathrm{ws} = R_\mathrm{reach}
    \end{aligned}  
  \label{eq:tool_reach_cond}
\end{equation}
where $R_\mathrm{reach}$ denotes the upper limit of the maximum linear distance that the port $\mathbf{P}_h$ can be separated from the workspace center $\mathbf{c}_\mathrm{ws}$.
This instrument length constraint assumes an ideal condition where there are no limits on the instrument's insertion direction and the instrument can penetrate straight through the workspace center. If necessary, this limit can be compensated by conservatively setting an allowable insertion depth.

The candidate port space $\mathcal{B}_\mathrm{reach}$ satisfying the instrument length condition is specified as a 3D spherical set with center $\mathbf{c}_\mathrm{ws}$ and radius $R_\mathrm{reach}$. Finally, by calculating the geometric intersection between this spherical space $\mathcal{B}_\mathrm{reach}$ and the abdominal wall ellipsoid region $\mathcal{B}_\mathrm{wall}$ representing the patient's body surface, the physically valid, conservatively pruned candidate port placement region $\mathcal{B}_P$ on the abdominal wall surface as follows:

\begin{equation}
  \mathcal{B}_\mathrm{port} = \mathcal{B}_\mathrm{reach} \cap \mathcal{B}_\mathrm{wall}.
  \label{eq:port_bound}
\end{equation}
Through this process, the initial search bounds of the left and right port coordinates $(u_h, v_h)$, which are independent optimization variables on the spherical coordinate system, are pruned in advance to within the valid region.

\subsubsection{Base Space Pruning}
Once the port location $\mathbf{P}_h$ is fixed within the valid port region $\mathcal{B}_P$ derived in the previous step, the 3D spatial coordinates of the manipulator wrist $\mathbf{W}_h(\mathbf{t})$ required to track an arbitrary target point $\mathbf{t} \in \mathcal{W}_h$ within the workspace are determined via \cref{eq:wrist}. 
Consequently, an Axis-Aligned Bounding Box (AABB) region $\mathcal{B}_\mathrm{wrist}$ that encompasses the range of motion of all generated wrist coordinates covering the entire workspace is calculated as follows:
\begin{equation}
  \mathcal{B}_\mathrm{wrist} = \prod_{i \in \{x,y,z\}} [W_{i,\min},\; W_{i,\max}], \quad \forall \mathbf{t} \in \mathcal{W}_h.
\end{equation}

Assuming the maximum reachable radius that the manipulator can fully extend is $d_\mathrm{max}$, a kinematic back-projection space $\mathcal{B}_\mathrm{shoulder}$ where the robot's shoulder joint must be located to satisfy the wrist range of motion $\mathcal{B}_\mathrm{wrist}$ can be defined. 
By linearly incorporating the robot hardware's inherent shoulder-base offset radius $D_\mathrm{torso}$ into this, the candidate region $\mathcal{B}_\mathrm{chest}$ where the robot base can be located is derived as follows:
\begin{equation}
  \begin{aligned}
    &\mathcal{B}_\mathrm{shoulder} = \prod_{i \in \{x,y,z\}} [W_{i,\max} - d_\mathrm{max},\; W_{i,\min} + d_\mathrm{max}],\\
    &\mathcal{B}_\mathrm{chest} = \prod_{i \in \{x,y\}} [S_{i,\min} - D_\mathrm{torso},\; S_{i,\max} + D_\mathrm{torso}].
  \end{aligned}
\end{equation}
where $S_{i,\min}$ and $S_{i,\max}$ are the minimum and maximum boundaries of the previously defined candidate shoulder region $\mathcal{B}_\mathrm{shoulder}$ along the $i$-axis, and $D_\mathrm{torso}$ denotes the maximum horizontal offset radius projected from the chest center to the shoulder joint. To satisfy the kinematic relationship of a robot where both arms originate from the base, the intersection of the candidate base regions of the left and right manipulators is calculated. By coupling this with the physical environmental constraint space $\mathcal{B}_\mathrm{phy}$, such as the location of the surgical bed in the operating room, the final conservatively pruned candidate base placement space $\mathcal{B}_\mathrm{final}$ is defined as follows:
\begin{equation}
  \mathcal{B}_\mathrm{final} = \mathcal{B}_\mathrm{chest,R} \cap \mathcal{B}_\mathrm{chest,L} \cap \mathcal{B}_\mathrm{phy}.
  \label{eq:chest_final}
\end{equation}

\subsubsection{Seed Sampling within the Pruned Space}
Efficient exploration can be achieved by performing seed sampling exclusively within the conservatively pruned candidate sub-regions $\mathcal{B}_P$ and $\mathcal{B}_\mathrm{final}$. 
Specifically, the left and right port coordinate pairs $(u_R, v_R, u_L, v_L)$ are generated within the candidate port region $\mathcal{B}_P$, and the base position coordinates $(b_x, b_y)$ are additionally sampled within the candidate base region $\mathcal{B}_\mathrm{final}$ coupled to the corresponding port condition, thereby constructing an 8-dimensional initial seed set $\{\mathbf{x}_i\}_{i=1}^N$.

At this time, Sobol sequence sampling is applied to secure a low-discrepancy sampling across the high-dimensional search space and prevent overlap between samples, and cases in which the two arms are tangled are excluded. 
The valid seed set refined through this process becomes the initial guess matrix $\mathbf{X} \in \mathbb{R}^{N \times 8}$ for performing the subsequent tensorized multi-start optimization of the placement.

\begin{algorithm}[t]
\caption{GPU-Accelerated Multi-Start Robust Placement}
\label{alg:optimization}
\begin{algorithmic}[1]
\REQUIRE Surgical Workspace $\mathcal{W}$, Robot DH Parameters, Tool Length $L_{\mathrm{tool}}$, Number of seeds $N$
\ENSURE Robust placement vector $\mathbf{x}^* = (\mathbf{b}^*, \mathbf{u}^*, \mathbf{v}^*)$
\STATE \textbf{Phase I: Problem Formulation}
\STATE Define optimization variables $\mathbf{x} \in \mathbb{R}^8$ and objective robust margin $J(\mathbf{x})$
\STATE \textbf{Phase II: Deterministic Search Space Pruning}
\STATE Compute valid port space $\mathcal{B}_P via geometric back-projection$
\STATE Determine valid base space $\mathcal{B}_\mathrm{final}$ satisfying RCM constraints
\STATE Initialize placement tensor $\mathbf{X}^{(0)} = \{\mathbf{x}_1, \dots, \mathbf{x}_N\} \in \mathbb{R}^{N \times 8}$ within $\mathcal{B}_\mathrm{final}$ using Sobol sequence
\STATE \textbf{Phase III: Multi-start Optimization with Worst-case Target Update}
\FOR{iteration $k=1$ to $K_{\max}$}
    \STATE \textit{// Inner Loop: Adversarial Target Search}
    \STATE Initialize targets using dense target tensor $\mathbf{T}$ or warm-start from previous loop
    \STATE Perform local refinement to find worst-case targets $\mathbf{t}_\mathrm{max}(\mathbf{x}_i)$ and $\mathbf{t}_\mathrm{min}(\mathbf{x}_i)$
    \STATE \textit{// Outer Loop: Placement Optimization}
    \STATE Evaluate outer loss $J(\mathbf{X}^{(k-1)})$ based on the derived worst-case targets
    \STATE Compute gradient tensor $\nabla_{\mathbf{X}} J$ using Autograd
    \STATE Update placement tensor: $\mathbf{X}^{(k)} \leftarrow \mathbf{X}^{(k-1)} - \eta \nabla_{\mathbf{X}} J$
\ENDFOR
\STATE Extract the best candidates $\mathbf{x}^* \in \mathbf{X}^{(K_{\max})}$ that minimize $J(\mathbf{x})$
\STATE \textbf{Feasibility Verification}: Perform parallel collision and joint limit checks on sorted $\mathbf{x}^*$ to return the robust valid placement
\end{algorithmic}
\end{algorithm}

%=============================================================
%=============================================================
\subsection{Phase III: Multi-start Optimization with Worst-case Target Update}
%=============================================================

In this phase, multi-start nonlinear optimization is performed using the previously derived initial seed group to minimize the worst-case deviation of the shoulder-wrist distance for the base location. Utilizing GPU tensorization allows thousands of initial seeds and placement candidates to be evaluated simultaneously in parallel.
The upper-level outer problem aims to minimize the total loss function $J(\mathbf{x})$ for the placement variable $\mathbf{x}$:
\begin{equation}
  \min_{\mathbf{x} \in \mathcal{X}} \; J(\mathbf{x}),
  \label{eq:outer}
\end{equation}
where $J(\mathbf{x})$ is defined as a function of $\mathbf{t}_{\mathrm{max}}^h(\mathbf{x})$ and $\mathbf{t}_{\mathrm{min}}^h(\mathbf{x})$, which are the points of extreme reachability for each arm independently explored in the lower-level inner problem (\cref{fig:overview}(b)).

\subsubsection{Extrema Properties}
The rationale for this bilevel optimization formulation is based on mathematical analysis showing that the maximum and minimum extrema of the shoulder-wrist distance $d_h(\mathbf{x}, \mathbf{t})$ induced under the RCM constraint are distributed asymmetrically within the workspace.

\textbf{Radial Parametrization:}
Since the trocar port $\mathbf{P}_h$ is fixed on the patient's abdominal wall surface and the surgical workspace $\mathcal{W}_h$ exists inside the abdomen, an arbitrary target point $\mathbf{t} \in \mathcal{W}_h$ within the workspace can be expressed as $\mathbf{t} = \mathbf{P}_h + \rho \hat{\mathbf{u}}$ using the radial direction unit vector $\hat{\mathbf{u}} = (\mathbf{t} - \mathbf{P}_h) / \|\mathbf{t} - \mathbf{P}_h\|$ from the port and the insertion depth distance $\rho = \|\mathbf{P}_h - \mathbf{t}\|$. Substituting this into \cref{eq:wrist}, the defining equation for the wrist coordinate, and expanding the squared distance term $d_h^2$ yields the following equality:
\begin{equation}
  d_h^2(\mathbf{x}, \mathbf{t}) = \rho^2 - 2\rho\bigl(L_\mathrm{eff\_tool} + \hat{\mathbf{u}}\cdot\mathbf{a}_h\bigr) + C(\hat{\mathbf{u}}),
  \label{eq:d_quadratic}
\end{equation}
where $\mathbf{a}_h = \mathbf{S}_h - \mathbf{P}_h$, and the constant term $C(\hat{\mathbf{u}})$ does not depend on $\rho$. Because the coefficient of $\rho^2$ in \cref{eq:d_quadratic} is $+1$, along a fixed radial direction $\hat{\mathbf{u}}$, $d_h^2$ constitutes a strictly convex quadratic function with respect to the variable $\rho$.

\textbf{Boundary Property of Maximum Distance:}
According to the property of a strictly convex quadratic function, the maximum value the function can take within a valid interval must occur at the boundary of that interval. Since the upper and lower limits of the insertion depth $\rho$ correspond to the outer boundary surface of the spherical workspace $\mathcal{W}_h$, the global maximum extension point $\mathbf{t}_\mathrm{max}^h$ for all radial directions $\hat{\mathbf{u}}$ is always located on the outer surface of the workspace.

\textbf{Internal Property of Minimum Distance:}
Conversely, the minimum value of the same quadratic function can occur at the vertex of the function, and the radial limit position $\rho^*(\hat{\mathbf{u}})$ of this vertex is calculated as follows:
\begin{equation}
  \rho^*(\hat{\mathbf{u}}) = L_\mathrm{eff\_tool} + \hat{\mathbf{u}}\cdot\mathbf{a}_h.
  \label{eq:rho_star}
\end{equation}
If the vertex $\rho^*$ is included within the interval, the minimum value is formed in the interior of the workspace. Therefore, the global minimum extension point $\mathbf{t}_\mathrm{min}^h$ can be located not only on the surface of the workspace but also at any arbitrary coordinate within its interior.

\textbf{Optimization Strategy:}
The asymmetry where the maximum extension point $\mathbf{t}_\mathrm{max}^h$ is fixed to the workspace boundary surface, whereas the minimum extension point $\mathbf{t}_\mathrm{min}^h$ must search the entire internal space, serves as the design rationale for the computational pipeline. As the placement variable $\mathbf{x}$ is updated, the robot's shoulder coordinate $\mathbf{S}_h(\mathbf{x})$ and port location $\mathbf{P}_h(\mathbf{x})$ change interdependently, meaning the physical location of the internal coordinate $\mathbf{t}_\mathrm{min}^h$ where the minimum value occurs also varies dynamically. Consequently, a previously fixed set of static sampling points cannot capture the dynamically varying worst-case kinematic singularities, necessitating the configuration of a bilevel optimization loop that dynamically re-executes the extrema search for every placement update in the outer loop.

\subsubsection{Inner Loop: Adversarial Target Search}
In the inner loop, while keeping the robot's spatial placement variable $\mathbf{x}$ provided by the outer loop fixed as a constant, the extreme points $\mathbf{t}_\mathrm{max}^h$ and $\mathbf{t}_\mathrm{min}^h$ of each manipulator's range of motion are reversely tracked. A target point $\mathbf{t}$ within the spherical workspace is parameterized based on a normalized feasible radius $r \in [0, 1]$ and a spherical coordinate system as follows:
\begin{equation}
  \mathbf{t}(r, \phi, \theta) =
  \mathbf{c}_\mathrm{ws} + R_\mathrm{ws}
  \begin{bmatrix}
    r \cos\theta \sin\phi \\
    r \sin\theta \sin\phi \\
    r \cos\phi
  \end{bmatrix}.
  \label{eq:spherical}
\end{equation}

Based on the geometric analysis results, the search limit for the maximum extreme point $\mathbf{t}_\mathrm{max}^h$ is confined to the surface area space fixed at $r=1$, while the search for the minimum extreme point $\mathbf{t}_\mathrm{min}^h$ is performed over the entire internal region of the workspace by designating the range $r \in [0, 1]$ as an adjustable variable. To induce simultaneous convergence of both extreme points, a minimization problem for the inner loss function $\mathcal{L}_\mathrm{inner}$ is established as follows:
\begin{equation}
  \min_{\mathbf{t}_\mathrm{min}^h \in \mathcal{W}_h, \, \mathbf{t}_\mathrm{max}^h \in \partial\mathcal{W}_h} \mathcal{L}_\mathrm{inner} = d_h(\mathbf{x}, \mathbf{t}_\mathrm{min}^h) - d_h(\mathbf{x}, \mathbf{t}_\mathrm{max}^h).
  \label{eq:inner_loss}
\end{equation}
To find the extreme points robustly The algorithm first projects a dense target tensor $\mathbf{T}$ into the workspace to evaluate the initial extrema globally. Then, gradient descent-based local refinement is performed to precisely capture the points of maximum retraction and maximum extension. A warm-start approach is subsequently applied during the optimization loop, reusing the target coordinates derived from the previous outer loop step as initial values for the next step. While this warm-start approach does not guarantee the global optimum for every iteration, it significantly improves convergence stability by efficiently tracking the dynamically shifting worst-case targets.

\subsubsection{Outer Loop: Placement Optimization}
In the outer loop, receiving the extreme point coordinates $\mathbf{t}_\mathrm{max}^h$ and $\mathbf{t}_\mathrm{min}^h$ updated through the adversarial search of the inner loop, the placement variable $\mathbf{x}$ is adjusted so that the shoulder-wrist distance $d_h(\mathbf{x}, \mathbf{t})$ in both worst-case conditions converges to the midpoint value $d_\mathrm{mid}$. The kinematic loss function imposed on each manipulator $h \in \mathcal{H}$ is as follows:
\begin{equation}
  J_h(\mathbf{x}) =
    \bigl(d_h(\mathbf{x}, \mathbf{t}_\mathrm{max}^h) - d_\mathrm{mid}\bigr)^2 +
    \bigl(d_h(\mathbf{x}, \mathbf{t}_\mathrm{min}^h) - d_\mathrm{mid}\bigr)^2.
  \label{eq:outer_loss}
\end{equation}

While conceptually similar to a pure minimax problem, a standard minimax formulation propagates gradients only to the worst-case arm or a single target. In contrast, the sum of squared extrema deviations structure adopted in this study applies a penalty to worst-case conditions while simultaneously propagating gradient flows for all manipulators. Thus, this implementation serves as a differentiable surrogate that evaluates candidate placements concurrently across all manipulators.

To enforce safe operating margins and avoid physical hardware interference, the final objective function $J(\mathbf{x})$ combines the minimum separation distance constraint between ports and the horizontal base-patient safety distance constraint as penalty terms to guarantee static spatial clearance:
\begin{align}
  J(\mathbf{x}) =\;& \sum_{h \in \mathcal{H}} J_h(\mathbf{x}) \notag \\
                   &+ \lambda_1 \sum_{i \neq j} \mathrm{ReLU}\bigl(D_\mathrm{port} - \|\mathbf{P}_i - \mathbf{P}_j\|\bigr) \notag \\
                   &+ \lambda_2 \cdot \mathrm{ReLU}\!\Biggl(1 - \frac{b_x^2}{(a_\mathrm{wall} + D_\mathrm{safety})^2} \notag \\
                   &\qquad\qquad\qquad\quad - \frac{b_y^2}{(b_\mathrm{wall} + D_\mathrm{safety})^2}\Biggr),
  \label{eq:total_loss}
\end{align}

where $D_\mathrm{port}$ and $D_\mathrm{safety}$ are the previously defined minimum required distance between ports and the horizontal safety distance offset. $\lambda_1$ and $\lambda_2$ are weighting coefficients for controlling the penalty functions. As hard constraints are relaxed to finite penalties during the optimization process, slight constraint violations may occur; therefore, a complete point-wise full-body self-collision check is performed on the final candidates during the post-processing verification stage.

\subsubsection{Tensorized Multi-Start Optimization}
Because the objective function \cref{eq:total_loss} exhibits non-convexity, relying on a single initial value entails the possibility of getting trapped in numerous local minima. To overcome this, a multi-start optimization strategy is utilized, simultaneously computing the multiple seed set obtained in the deterministic space pruning step of Section III-C. The entire seed array is stacked into a batch tensor into a single batch tensor $\mathbf{X} \in \mathbb{R}^{B \times D}$ ($B$: batch size, $D$: variable dimension), allowing all kinematic calculations and loss function update steps of the inner and outer loops to be processed in batch concurrently. Because this structure shares the GPU's large-scale parallel computing architecture, computational many candidates are evaluated in parallel even if the initial number of seeds $B$ increases or the variable dimension grows due to dual-arm scale-up. The placement results obtained through the upper-level tensor loss function optimization primarily optimize the geometric proximity of the shoulder-wrist distance margin.

\subsubsection{Feasibility Verification}
While the tensorized optimization stage efficiently generates promising placement candidates based on the shoulder-wrist surrogate metric and soft geometric penalties, it does not guarantee full kinematic or physical feasibility. Therefore, a final verification stage evaluates these top-ranked candidates. For a discretized set of target samples within the workspace, a full-body inverse kinematics and collision checking routine is executed using the GPU-accelerated library cuRobo~\cite{Sundaralingam2023}. 

During this verification, a candidate is deemed feasible only if all evaluated discrete workspace samples successfully satisfy the joint limits and the self-collision model. For a dual-arm system, both arms must simultaneously satisfy the conditions for the paired targets. The cuRobo verification exclusively evaluates point-wise static IK feasibility and robot self-collision. External operating room obstacles or the patient's body are implicitly avoided through the geometric static spatial clearance constraints (base-patient distance and inter-port spacing) enforced during optimization, though explicit environmental collision objects can be integrated in future extensions. Furthermore, these static spatial clearance constraints, which were relaxed into soft penalties, are re-verified as hard conditions. 

The highest-ranking candidate that passes this verification for all evaluated workspace samples is selected as the selected verified placement. While the proposed computational framework outputs the precise coordinates for the robot base and ports, physically executing this setup in the operating room---such as via automated mobile base navigation, AR-guided port incision, or a fully automated ``one-click'' docking workflow---remains an important direction for future system integration and is outside the scope of this paper.

%=============================================================
\section{Experiments and Results}
\label{sec:experiments}
%=============================================================

This section evaluates the effectiveness of the proposed setup optimization framework. Specifically, the experiments are designed to address the following key evaluation questions:
1) How accurately can the software-defined RCM be realized on physical hardware?
2) How essential is the simultaneous co-optimization of both the base and ports for heterogeneous robots?
3) How effectively does geometric pruning reduce the search space and computational time?
4) Does the optimal setup facilitate stable kinematic continuity during continuous trajectory tracking?
5) How sensitive is the derived optimal setup to base positioning errors?

\subsection{RCM Kinematics Error Verification}
\begin{figure}[h]
  \centering
  \includegraphics[width=\linewidth]{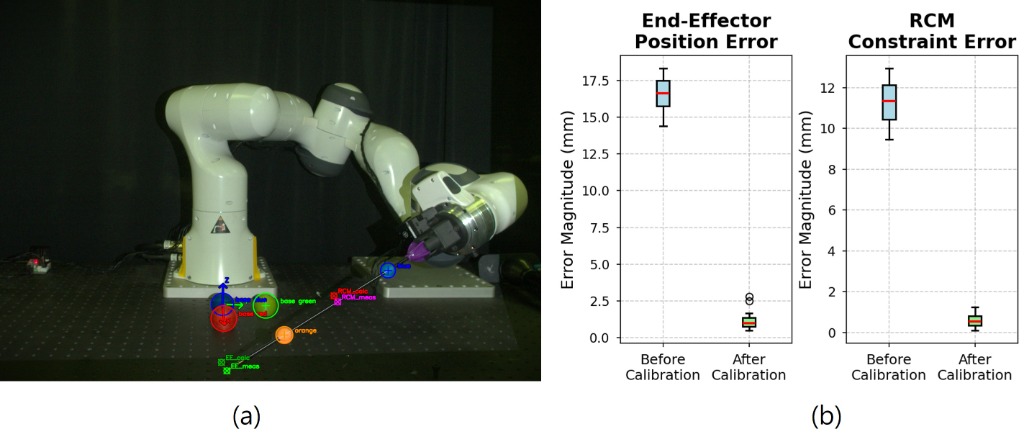}
  \caption{
    Physical setup for evaluating software-defined RCM accuracy on the FR3. (a) Marker-based point-cloud measurements using Zivid to estimate the instrument shaft direction, tip position, and RCM position. (b) Comparison of errors before and after LM calibration.
  }
  \label{fig:exp_kinematics}
\end{figure}

Although the software RCM implementation based on geometric decoupling mathematically possesses a theoretical error of zero, physical kinematic errors occur during actual hardware operation due to manipulator joint clearances and manufacturing tolerances of DH parameters. To empirically verify this error level, the tool's shaft vector and the RCM error were estimated using a 3D camera (Zivid, featuring a nominal point precision of 80\,$\mu$m) and spherical markers (\Cref{fig:exp_kinematics}).

First, three reference markers were installed in front of the robot base $b$ to register the point cloud coordinate system acquired by the camera with the robot's base coordinate system. Two spherical markers were attached to the surgical tool shaft, each located at a constant distance from the end-effector. Based on the vector connecting the center points of the two markers observed through the camera, the directional unit vector $\mathbf{u}_{shaft}$ pointing from the tool tip toward the RCM was derived identically to the equation in the main text. By moving in the opposite direction along this axis from the marker closer to the tool tip by a calibrated offset distance, the actual physical position of the tool tip $\mathbf{p}_{targ}^{real}$ was estimated.
Furthermore, since the theoretical distance $\|\mathbf{p}_{rcm} - \mathbf{p}_{targ}\|$ between the target $\mathbf{p}_{targ}$ and the RCM $\mathbf{p}_{rcm}$ is calculated via robot kinematics at every control cycle, forward projection by this distance from the camera-estimated $\mathbf{p}_{targ}^{real}$ position along the previously obtained $\mathbf{u}_{shaft}$ direction allows for the precise inverse calculation of the actual robot's physical RCM position $\mathbf{p}_{rcm}^{real}$.

\begin{table}[h]
  \caption{Mean Tool-Tip and RCM Errors Before and After Calibration}
  \label{tab:kinematic_error}
  \centering
  \begin{tabular}{l c c c}
    \hline\hline
    \makecell{\textbf{Mean Error} \\ \textbf{Metric}} & \makecell{\textbf{Theoretical} \\ \textbf{IK}} & \makecell{\textbf{Physical} \\ \textbf{(Before Calib)}} & \makecell{\textbf{Physical} \\ \textbf{(After LM Calib)}} \\
    \hline
    EE Position  & $\sim 0.00$\,mm & 16.59\,mm & \textbf{1.12\,mm} \\
    RCM Pivot    & $\sim 0.00$\,mm & 11.27\,mm & \textbf{0.58\,mm} \\
    \hline\hline
  \end{tabular}
\end{table}

For this experiment, a dataset of 200 physical robot poses within the target workspace was collected via the camera; 150 poses were randomly selected to fit the calibration model, while the remaining 50 unseen poses were used purely for evaluation. As shown in \Cref{tab:kinematic_error}, although the error of the inverse kinematics (Theoretical IK) calculation via geometric mapping converges to 0, a physical error of approximately 11$\sim$16\,mm was observed before calibration. However, after applying a Levenberg-Marquardt (LM)-based kinematic calibration that compensates for the zero-offset variables ($\Delta q$) of each joint~\cite{kin_calib}, the mean tool-tip position error of the surgical target ($\mathbf{p}_{targ}^{real}$) significantly decreased to 1.12\,mm, and the mean RCM pivot ($\mathbf{p}_{rcm}^{real}$) error to 0.58\,mm. This demonstrates that the software RCM-based adapter system can achieve submillimeter-level average RCM errors within the evaluated workspace, validating its physical applicability.

\subsection{Ablation Study on Port and Base Placement}
An ablation study was conducted to demonstrate that co-optimization is essential because the robot's base and port locations are strongly coupled kinematically. All ablation experiments and optimization calculations were performed identically under the conditions of $N=2048$ initial seeds and 400 iterative optimization loops on a single desktop PC (Intel Core i7-14700K CPU, NVIDIA RTX 4070 Super GPU). To ensure the universality of the experiment, kinematic diversity was validated by cross-applying three representative laparoscopic surgical targets with different workspace locations (cholecystectomy, prostatectomy, and appendectomy) and the following three heterogeneous robot platforms:
1) UR3: A compact 6-DoF manipulator characterized by a short reach (approx. 500\,mm) and a lack of kinematic redundancy.
2) FR3: A 7-DoF manipulator featuring a longer reach (approx. 855\,mm) and kinematic redundancy.
3) RB-Y1: A humanoid-style dual-arm platform sharing a single torso, with each arm providing 7-DoF (approx. 600\,mm reach to wrist).
By applying the identical BPO framework across these distinct platforms, the study aims to validate its universality across varying degrees of reach, redundancy, and single/dual-arm morphologies.

Standard placement values for manual laparoscopic surgery presented in the medical literature were incorporated as the literature-derived heuristic baseline for comparison. Since traditional medical guidelines describe the placement of ports and the surgeon qualitatively based on anatomical landmarks, this study performed quantitative mapping of these anatomical locations to spherical coordinates $(u_h, v_h)$ on the 3D abdominal wall ellipsoid model and the standard surgical bed standing distance $(b_x, b_y)$ to establish the baseline parameters for the control group:
\begin{itemize}
    \item \textbf{Cholecystectomy(CCY)~\cite{Davis2022}:} Applies a 4-port diamond placement (Camera: Umbilicus, Main working port: Epigastric, Assistant/Retraction ports: Right subcostal and Right flank), and the surgeon (base) is located on the patient's left side.
    \item \textbf{Prostatectomy(RP)~\cite{Guillonneau2000}:} Applies a Montsouris 5-port fan placement (Camera: Umbilicus, Main/Assistant ports: Left iliac fossa, Suprapubic, McBurney's point, Right pararectal), and the right-handed surgeon (base) is located on the patient's left side.
    \item \textbf{Appendectomy(AP)~\cite{Ng2003}:} Applies a 3-port triangulation placement (Camera: Periumbilical/Left suprapubic, Working ports: Left lower quadrant and Right lower quadrant), and the surgeon (base) is located on the patient's left side.
\end{itemize}

\begin{table}[t]
  \caption{Specifications of the Evaluation Scenarios}
  \label{tab:exp_setup}
  \centering
  \begin{tabular}{l l}
    \hline\hline
    \textbf{Category} & \textbf{Details} \\
    \hline
    \multicolumn{2}{l}{\textbf{Target Scenarios}} \\
    \hspace{3mm} Robotic Platforms (\# DoF) & UR3(6), FR3(7), RB-Y1(7, dual-arm) \\
    \hspace{3mm} Surgical Targets & CCY, RP, AP \\
    \hspace{3mm} Target Radius ($R_{ws}$) & 100\,mm sphere\\
    \hspace{3mm} IK eval. Samples & 100 points in $\mathcal{W}$ \\
    \multicolumn{2}{l}{\textbf{Compute Environment}} \\
    \hspace{3mm} CPU & Intel Core i7-14700K \\
    \hspace{3mm} GPU & NVIDIA RTX 4070 Super \\
    \hline\hline
  \end{tabular}
\end{table}

For each surgical environment, the following three scenarios were compared for the two main working ports:
1) \textbf{[Med + Opt]}: Base fixed at the literature-derived heuristic position, only ports optimized.
2) \textbf{[Opt + Med]}: Ports fixed at the literature-derived heuristic positions, only base optimized.
3) \textbf{[Opt + Opt] (Proposed)}: Both base and ports globally and simultaneously optimized.

\begin{table*}[t]
\caption{Base and Port Optimization Ablation Study Results. The bold text indicates the best performance among the compared conditions.}
\label{tab:ablation}
\centering
\begin{tabular}{c c c | c c | c c | c c}
\hline\hline
\multirow{2}{*}{\makecell{\textbf{Robot} \\ ($d_\mathrm{mid}$ [m])}} & \multicolumn{2}{c|}{\textbf{Condition}} & \multicolumn{2}{c|}{\textbf{Cholecystectomy}} & \multicolumn{2}{c|}{\textbf{Prostatectomy}} & \multicolumn{2}{c}{\textbf{Appendectomy}} \\
& \textbf{Base} & \textbf{Port} & IK Succ. [\%] & $d_h$ [m] & IK Succ. [\%] & $d_h$ [m] & IK Succ. [\%] & $d_h$ [m] \\
\hline
\multirow{3}{*}{\makecell{UR3 \\ (0.319)}}
& Med & Opt & 100 & 0.300 $\pm$ 0.023 & 100 & 0.310 $\pm$ 0.011 & 34 & 0.324 $\pm$ 0.011 \\
& Opt & Med & 92 & 0.329 $\pm$ 0.022 & 100 & 0.328 $\pm$ 0.015 & 92 & 0.313 $\pm$ 0.035 \\
& Opt & Opt & \textbf{100} & \textbf{0.321 $\pm$ 0.006} & \textbf{100} & \textbf{0.321 $\pm$ 0.006} & \textbf{100} & \textbf{0.320 $\pm$ 0.005} \\
\hline
\multirow{3}{*}{\makecell{FR3 \\ (0.475)}}
& Med & Opt & 85 & 0.462 $\pm$ 0.019 & 100 & 0.493 $\pm$ 0.018 & 100 & 0.485 $\pm$ 0.015 \\
& Opt & Med & 61 & 0.486 $\pm$ 0.023 & 100 & \textbf{0.481} $\pm$ 0.018 & 97 & \textbf{0.482} $\pm$ 0.036 \\
& Opt & Opt & \textbf{100} & \textbf{0.486 $\pm$ 0.012} & \textbf{100} & 0.489 $\pm$ \textbf{0.013} & \textbf{100} & 0.487 $\pm$ \textbf{0.008} \\
\hline
\multirow{3}{*}{\makecell{RB-Y1 \\ (0.492)}}
& Med & Opt & 100 & 0.575 $\pm$ \textbf{0.027} & 100 & 0.643 $\pm$ 0.026 & 100 & 0.593 $\pm$ 0.022 \\
& Opt & Med & 30 & 0.663 $\pm$ 0.030 & 97 & 0.583 $\pm$ \textbf{0.024} & 43 & 0.534 $\pm$ 0.053 \\
& Opt & Opt & \textbf{100} & \textbf{0.484} $\pm$ 0.029 & \textbf{100} & \textbf{0.472} $\pm$ 0.026 & \textbf{100} & \textbf{0.461 $\pm$ 0.026} \\
\hline
\hline
\end{tabular}
\end{table*}

In each scenario, the workspace was uniformly sampled to evaluate the Inverse Kinematics (IK) Success Rate (satisfying both the RCM constraint and joint limits) and the shoulder-wrist distance margin $d_h(\mathbf{x}, \mathbf{t})$ (Mean $\pm$ Std). As shown in \Cref{tab:ablation}, compared to heuristic baselines where either the base or ports were fixed, the proposed co-optimization framework yielded higher overall IK solvability and a more robust kinematic margin. Instead of merely minimizing the mean distance error, the minimax-based objective actively bounded the extreme values ($d_\mathrm{min}$ and $d_\mathrm{max}$), effectively compressing the standard deviation of $d_h$ in most cases. This ensures that the robot maintains a uniform posture without encountering severe reach extensions or retractions near the workspace boundaries.

Examining \cref{tab:ablation}, it is evident that the proposed co-optimization (Opt+Opt) enhances kinematic robustness. In the FR3 cholecystectomy case, the partial optimizations (Med+Opt, Opt+Med) exhibited low IK success rates of 85\% and 61\%, respectively, whereas Opt+Opt achieved a 100\% success rate while simultaneously suppressing the standard deviation (0.023$\rightarrow$0.012). Note that in scenarios like FR3 prostatectomy, the heuristic baseline (Opt+Med) achieved a mean slightly closer to the midpoint margin. However, Opt+Opt still provided competitive solvability while successfully bounding the variance. Furthermore, in the prostatectomy environment with the dual-arm humanoid robot (RB-Y1), where the strong coupling between the base and ports is extremely pronounced, Med+Opt yielded a 100\% success rate, but the average distance formed at $0.643\,\mathrm{m}$, which deviates from the midpoint margin ($d_\mathrm{mid}=0.492\,\mathrm{m}$), causing a highly constrained posture that requires excessive arm extension. In contrast, Opt+Opt stably centered the distance near the midpoint margin at $0.472\,\mathrm{m}$ while maintaining full reachability.

Additionally, it was verified whether the top placement candidates derived from the proposed Opt+Opt method satisfy the formulated geometric safety constraints. All selected placements satisfied the specified inter-port and base-clearance constraints after final verification. For the dual-arm robot RB-Y1, the separation distance between the derived left and right ports was measured at $9.9\,\mathrm{cm}$ for prostatectomy, $8.3\,\mathrm{cm}$ for appendectomy, and $11.7\,\mathrm{cm}$ for cholecystectomy, which all satisfy the minimum required inter-port distance ($D_\mathrm{port} = 8\,\mathrm{cm}$).

\begin{table*}[t]
  \caption{Optimization Results: Base and Port Coordinates and Computation Times for Dual-Arm Manipulator (RB-Y1). \\ The runtime statistics were aggregated across 10 independent trials.}
  \label{tab:exp_coords}
  \centering
  \small
  \begin{tabular*}{\textwidth}{@{\extracolsep{\fill}} l cc cc cc cc c c }
    \hline\hline
    \multirow{2}{*}{\textbf{Surgery}} & \multicolumn{2}{c}{\textbf{Base Pos. [m]}} & \multicolumn{2}{c}{\textbf{Base Orient. [$^{\circ}$]}} & \multicolumn{2}{c}{\textbf{Left Port [$^{\circ}$]}} & \multicolumn{2}{c}{\textbf{Right Port [$^{\circ}$]}} & \textbf{Inter-Port} & \textbf{Comp. Time} \\
    \cline{2-3} \cline{4-5} \cline{6-7} \cline{8-9}
    & $x$ & $y$ & $\Delta\psi$ & $\Delta\theta$ & $u_L$ & $v_L$ & $u_R$ & $v_R$ & $D_{port}$ [cm] & (Mean $\pm$ SD) [s] \\
    \hline
    Cholecystectomy & $-0.52$ & $+0.21$ & $-14.6$ & $-0.1$ & $\phantom{0}86.6$ & $39.0$ & $130.5$ & $24.1$ & $11.7$ & $51.93 \pm 2.84$ \\
    Prostatectomy   & $-0.01$ & $-0.63$ & $+89.2$ & $-0.1$ & $251.1$ & $61.9$ & $286.3$ & $62.6$ & $9.9$  & $48.06 \pm 2.15$ \\
    Appendectomy    & $-0.02$ & $-0.62$ & $+81.1$ & $-0.1$ & $273.7$ & $47.9$ & $308.8$ & $55.5$ & $8.3$  & $54.28 \pm 3.02$ \\
    \hline\hline
  \end{tabular*}
\end{table*}

\begin{figure*}[t]
  \centering
  \includegraphics[width=\textwidth]{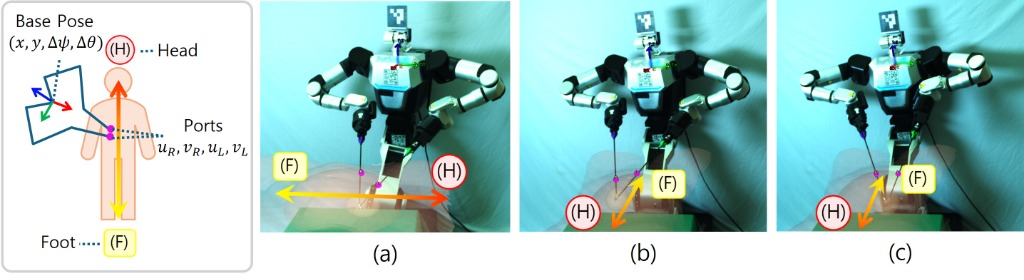}
  \caption{Static AR-based visualization of optimized base and port placements on the physical RB-Y1 platform. The schematic indicates the patient orientation (H: head; F: feet) and placement variables. Panels (a)--(c) show the computed arrangements for cholecystectomy, prostatectomy, and appendectomy, respectively. Continuous trajectory evaluation is performed separately in simulation.}
  \label{fig:exp_bpo}
\end{figure*}

To intuitively visualize these optimized configurations, a static AR-based hardware demonstration was performed using the actual RB-Y1 robot (\cref{fig:exp_bpo}). While rigorous point-wise collision verification was performed via the model-based simulation (see \Cref{sec:experiments}-C), this static hardware overlay intuitively illustrates the spatial feasibility and appropriate geometric clearance of the derived base and port locations in a physical operating room setup.

\subsection{Effectiveness of Deterministic Space Pruning}
Since the proposed placement framework in this study must derive a valid kinematic solution within a high-dimensional non-linear search space, sample efficiency is important. To quantitatively evaluate how effectively the proposed deterministic space pruning technique compresses the search space, a Monte Carlo volume estimation ($10^6$ uniform samples) was performed (\Cref{tab:pruning_volume}). When evaluating the 5-dimensional search space for single-arm robots (UR3, FR3) and the 8-dimensional space for the dual-arm humanoid (RB-Y1), the deterministic pruning technique effectively eliminated up to 93.9\% of the physically unreachable blind spots. This blocks computational waste in the subsequent optimization pipeline.

\begin{table}[h]
  \caption{Search Space Volume Reduction via Deterministic Pruning}
  \label{tab:pruning_volume}
  \centering
  \begin{tabular}{l c c c}
    \hline\hline
    \textbf{Robot Platform} & \textbf{Original} & \textbf{Pruned} & \textbf{Reduction} \\
    \hline
    UR3 (5 variables)   & 100\% & 6.1\% & 93.9\% \\
    FR3 (5 variables)   & 100\% & 21.0\% & 79.0\% \\
    RB-Y1 (8 variables) & 100\% & 10.5\% & 89.5\% \\
    \hline\hline
  \end{tabular}
\end{table}

To confirm the practical impact of this spatial compression on convergence, performance was analyzed with and without pruning while increasing the number of initial seeds ($N$).

\begin{figure}[h]
  \centering
  \includegraphics[width=\linewidth]{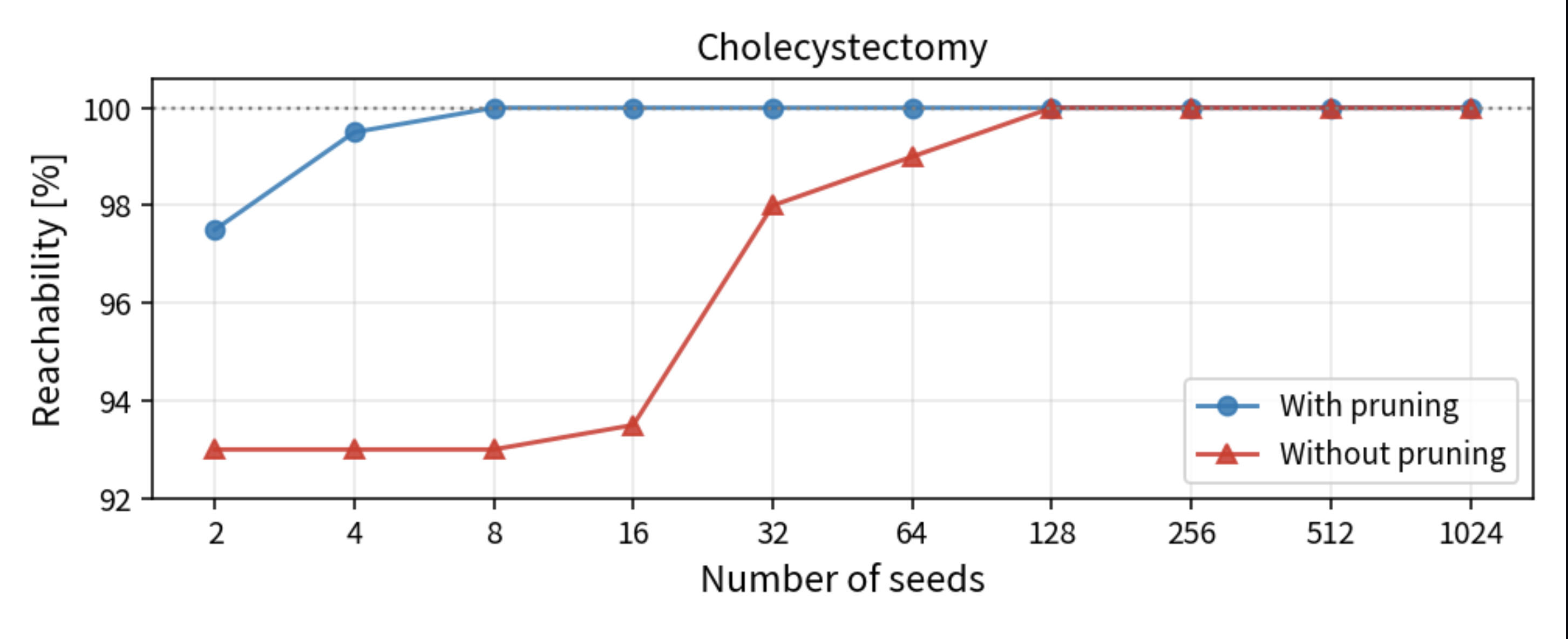}
  \caption{
    Surrogate-based workspace coverage before final verification versus the number of initial placements N for the RB-Y1 cholecystectomy scenario. Coverage is the percentage of evaluated targets satisfying the geometric surrogate criterion. In this evaluation, pruning achieved 100\% surrogate coverage with N = 8. Final collision-verified candidate counts are reported separately in \cref{tab:exp_unique_candidates}.
  }
  \label{fig:exp_pruning}
\end{figure}

\cref{fig:exp_pruning} illustrates the trend of the surrogate-based workspace coverage. Without pruning, the majority of the seeds are initialized in an infeasible zone near kinematic singularities, causing computational inefficiency. Consequently, with a limited number of seeds ($N \le 64$), even the best solution failed to secure full coverage and exhibited unstable convergence. Conversely, when pruning is applied, the search space is densified into valid regions, achieving 100% surrogate-based workspace coverage at $N=8$ in the evaluated scenario.

\begin{table}[h]
  \caption{Feasible and Distinct Final Placements After Verification ($N=1024$)}
  \label{tab:exp_unique_candidates}
  \centering
  \begin{tabular}{l c c | c c}
    \hline\hline
    \multirow{2}{*}{\textbf{Surgery Type}} & \multicolumn{2}{c|}{\textbf{w/o Pruning}} & \multicolumn{2}{c}{\textbf{w/ Pruning}} \\
    \cline{2-5}
    & \textbf{Feasible} & \textbf{Distinct} & \textbf{Feasible} & \textbf{Distinct} \\
    \hline
    Prostatectomy   & 30 & 1 & 11 & 3 \\
    Appendectomy    & 0  & 0 & 83 & 6 \\
    Cholecystectomy & 0  & 0 & 4  & 3 \\
    \hline\hline
  \end{tabular}
\end{table}

Furthermore, the pool of multimodal solutions secured when sufficient computational resources ($N=1024$) are allocated is summarized in \cref{tab:exp_unique_candidates}. While \cref{fig:exp_pruning} plots surrogate reachability during optimization, the ``Feasible candidates'' in \cref{tab:exp_unique_candidates} denote valid solutions that have rigorously passed all strict final constraints, including point-wise static IK feasibility and full-body self-collision verification. Since numerous initial seeds can converge to the same local minima, density-based clustering (DBSCAN, with $\epsilon=0.1\,\mathrm{m}$ and $min\_samples=1$ on unscaled spatial coordinates) was applied to filter out spatially distinct (unique) placements. Experimental results indicate that without pruning, 0 feasible candidates were found in appendectomy and cholecystectomy. In prostatectomy, 30 candidates were feasible, but clustering confirmed they lacked solution diversity, as they all converged to a single placement (Distinct=1). Conversely, when pruning was applied, 3 to 6 distinct multimodal solutions were stably discovered per surgery type.

In terms of computational runtime under the specified GPU environment ($N=2048$, 400 iterations), the time required to complete the entire pipeline averaged $51.5 \pm 2.6$ seconds. This runtime roughly breaks down into 1\,s for deterministic pruning preprocessing, 46\,s for the tensorized gradient optimization, and 4.5\,s for the final point-wise full-body self-collision verification using cuRobo. Notably, under the tested configurations, similar runtime was observed between the single-arm robot and the dual-arm humanoid. Considering that it typically takes over 12$\sim$15 minutes for an experienced surgical team to manually prepare a robotic system~\cite{schans2020davinci}, the proposed optimization algorithm can be executed during the pre-operative patient preparation phase without materially delaying the workflow.

\subsection{Continuous Trajectory Validation}
Kinematic simulations were performed to evaluate whether the point-wise IK feasibility provided by the optimization framework is stably maintained when tracking a continuous trajectory. For a 6-DoF manipulator, maintaining the RCM constraint across a wide workspace can sometimes cause the inverse kinematic solution to experience branch jumps or approach singularities due to a lack of redundancy. Leveraging a 7-DoF robot arm with redundancy offers more flexibility to mitigate these issues.

\begin{figure*}[t]
  \centering
  \includegraphics[width=\textwidth]{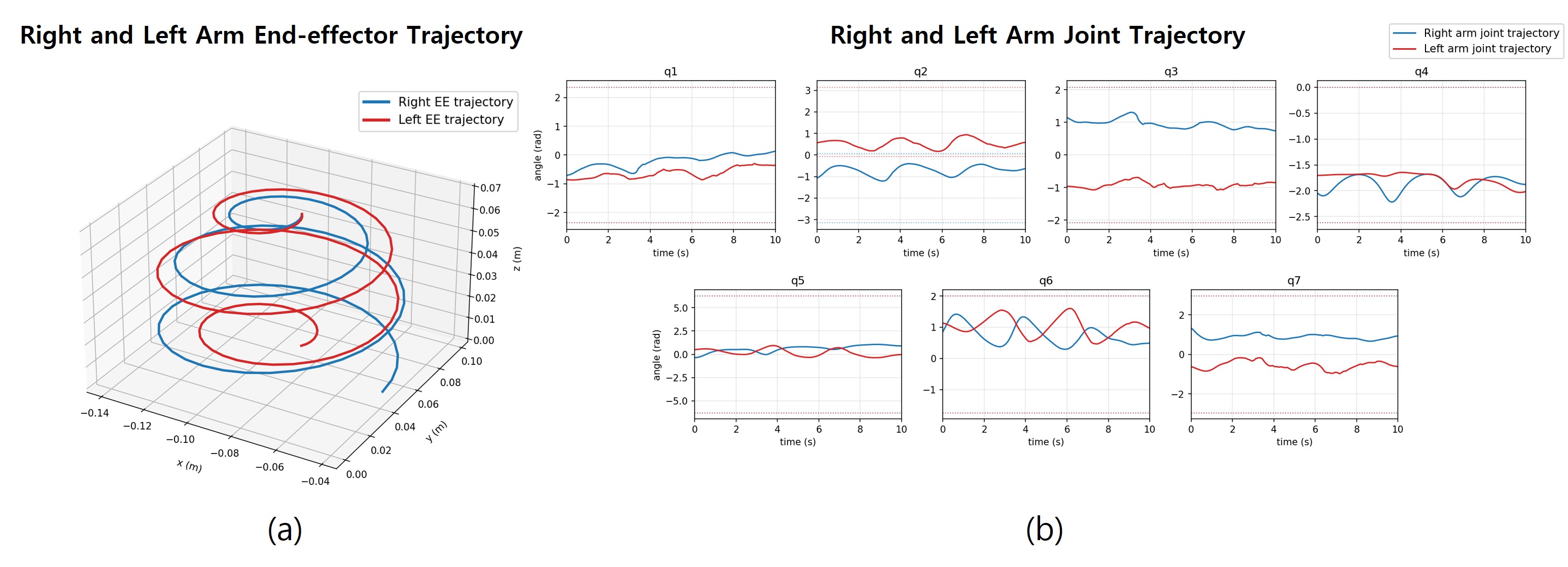}
  \caption{Simulated 10-s spiral motion of the RB-Y1 using the optimized placement. (a) Tool-tip trajectories. (b) Joint-angle histories for the two arms. No IK branch jumps or joint-limit violations were observed along the evaluated trajectory. Dashed lines indicate the joint limits.}
  \label{fig:exp_trajectory}
\end{figure*}

To evaluate this, a kinematic simulation was conducted using the optimized setup for the 7-DoF dual-arm robot (RB-Y1), tracking a 3D spiral trajectory inside the abdominal cavity for 10 seconds. As shown in \cref{fig:exp_trajectory}, the joint trajectories ($q_1 \sim q_7$) for each manipulator maintained smooth curves. No branch jumps or joint-limit violations were observed in the evaluated trajectory. A minimum joint-limit margin was preserved throughout the motion. This demonstrates that the derived optimal placement facilitates stable kinematic continuity during continuous trajectory tracking within the simulated scope.

\subsection{Sensitivity to Base Positioning Errors}
In a real operating room, small positioning tolerances regarding the base coordinates can occur due to mobile base navigation errors or manual cart placement. To verify the robustness of the kinematic margin ($d_h$) against base translation errors, Monte Carlo simulations were performed 100 times for each scenario and error magnitude. Random base translations in arbitrary directions with fixed radial magnitudes of 1\,cm, 3\,cm, and 5\,cm were injected into the optimal base coordinates of the dual-arm robot (RB-Y1). The IK was computed assuming the robot controller perfectly knows the perturbed base pose, isolating the geometric sensitivity of the planned setup from calibration errors.

\begin{table}[h]
  \caption{Mean Reachability [\%] under Base Translation Errors (100 Trials)}
  \label{tab:exp_robustness}
  \centering
  \begin{tabular}{l c c c}
    \hline\hline
    \textbf{Surgery Type} & \textbf{1\,cm Error} & \textbf{3\,cm Error} & \textbf{5\,cm Error} \\
    \hline
    Cholecystectomy & 98.7\% $\pm$ 1.2 & 95.2\% $\pm$ 3.8 & 90.7\% $\pm$ 6.1 \\
    Prostatectomy   & 98.5\% $\pm$ 1.5 & 97.1\% $\pm$ 2.9 & 96.9\% $\pm$ 3.4 \\
    Appendectomy    & 95.7\% $\pm$ 4.2 & 94.0\% $\pm$ 5.5 & 93.2\% $\pm$ 6.8 \\
    \hline\hline
  \end{tabular}
\end{table}

As summarized in \cref{tab:exp_robustness}, in a 1\,cm translation error environment , the setup maintained over 95\% mean reachability across all surgeries. Even with a larger 5\,cm translation error, the mean reachability gracefully degraded but remained above 90\%. It is important to note that this evaluates mean workspace reachability, not the percentage of placements maintaining 100\% full reachability. Furthermore, this sensitivity analysis is strictly limited to base translation errors; robustness against port insertion errors, base orientation errors, or patient deformation remains an area for future investigation.

%=============================================================
\section{Discussion}
\label{sec:discussion}
%=============================================================
The BPO framework presented in this study addresses the pre-operative setup planning bottleneck for RAMIS by systematically navigating the strongly coupled search space of base and port locations. By centering the shoulder-wrist distance near the robot's ideal posture, the optimized setup provides a robust initial configuration that mitigates the risk of singularities and joint limits.

\subsection{Practical Applicability and Future Extensions}
From a practical standpoint, determining appropriate placements within approximately a minute facilitates integration into the typical pre-operative workflow. While this study focuses solely on deriving a static setup plan, securing a sufficient kinematic margin in advance acts as a necessary foundation for future reactive control. By combining the optimized static placement with dynamic active constraint techniques~\cite{Marinho2019} or whole-body control frameworks~\cite{Dietrich2011}, future systems could potentially adapt to intra-operative anatomical motion or unexpected obstacles in real time. 

\subsection{Limitations}
The scope of this study is strictly limited to static pre-operative setup planning. Intra-operative dynamics, such as patient respiration, postural changes, and soft-tissue deformations, are not accounted for in the current model. Furthermore, the optimization relies on a geometric surrogate metric accompanied by discrete point-wise IK verification; thus, continuous-path feasibility is not mathematically proven for all possible trajectories, though it demonstrated stability in the simulated evaluations.

Additionally, the physical execution steps, including AMR navigation, physical cart docking, and trocar insertion, were not experimentally verified and remain outside the present scope. As demonstrated by the sensitivity analysis, positioning errors can induce a degradation in workspace reachability. Therefore, real-world deployment may necessitate a fast post-placement verification step or a localized re-planning routine immediately after the physical docking is completed.

%=============================================================
\section{Conclusion}
\label{sec:conclusion}
%=============================================================
This study proposed a computational Base and Port Placement Optimization (BPO) framework to streamline the pre-operative setup of heterogeneous manipulators for robot-assisted minimally invasive surgery. To address the strong kinematic coupling between the base and access ports, the framework recommends a joint configuration adapted to the specific robot geometry, patient model, and target workspace. The method removes unsuitable search regions via deterministic pruning and evaluates the remaining candidates in parallel using a GPU. Across three robot platforms and three representative laparoscopic scenarios, the proposed co-optimization strategy provided robust kinematic reachability, completing the computational planning process in approximately 52\,s on average. While physical docking execution and adaptation to intra-operative anatomical motion remain important directions for future integration, this framework provides a practical computational foundation for deploying general-purpose manipulators in surgical environments.

\bibliographystyle{IEEEtran}
\bibliography{ref}

\end{document}